%% file: main.tex
\documentclass{article}
\usepackage{arxiv}

\usepackage[numbers]{natbib}
\usepackage{times}  
\usepackage{helvet}  
\usepackage{courier}
\usepackage{graphicx} 

\usepackage{algorithm}
\usepackage{algorithmic}
\usepackage{makecell}
\usepackage{float}
\usepackage{xcolor}
\usepackage{hyperref}

\definecolor{codegreen}{rgb}{0.2,0.5,0.2}
\definecolor{codegray}{rgb}{0.5,0.5,0.5}
\definecolor{codepurple}{rgb}{0.58,0,0.82}
\definecolor{backcolour}{rgb}{0.95,0.95,0.92}

\usepackage{newfloat}
\usepackage{listings}
\floatstyle{ruled}
\newfloat{listing}{tb}{lst}{}
\floatname{listing}{Listing}

\lstdefinestyle{python_highlight}{
    backgroundcolor=\color{backcolour},   
    commentstyle=\color{codegreen},
    keywordstyle=\color{magenta},
    numberstyle=\tiny\color{codegray},
    stringstyle=\color{codepurple},
    basicstyle=\footnotesize,
    breakatwhitespace=false,         
    breaklines=true,                 
    captionpos=b,                    
    keepspaces=true,                 
    numbers=left,                    
    numbersep=5pt,                  
    showspaces=false,                
    showstringspaces=false,
    showtabs=false,                  
    tabsize=2
}
 
\input{HDDL}
\input{robot_language}
\input{RLC}

\begin{document}

\title{AMPLIFIED: A Modular Toolchain for Evaluating Deliberative Planning and Verifiable Execution in Robotics
}                      

\author{
Baptiste Pelletier\\
Fédération ONERA ISAE-SUPAERO ENAC\\
Université de Toulouse, Toulouse, 31055, France\\
\texttt{baptiste.pelletier@isae-supaero.fr}
\And
Jane Jean Kiam\\
University of the Bundeswehr Munich\\
Werner Heisenberg Weg 39, Neubiberg, 85579, Germany\\
\texttt{jane.kiam@unibw.de}\\
\And
Kai Sommer\\
University of the Bundeswehr Munich\\
Werner Heisenberg Weg 39, Neubiberg, 85579, Germany\\
\texttt{kai.sommer@unibw.de}
\And
Alexandre Albore\\
Fédération ONERA ISAE-SUPAERO ENAC\\
Université de Toulouse, Toulouse, 31055, France\\
\texttt{alexandre.albore@onera.fr}\\
\And
Caroline P. C. Chanel\\
Fédération ONERA ISAE-SUPAERO ENAC\\
Université de Toulouse, Toulouse, 31055, France\\
\texttt{caroline.chanel@isae-supaero.fr}\\
}

\maketitle

\begin{abstract}
The wide catalogue of planners enables mission-planning solutions to be tailored to assumptions made on the environment and user needs.
However, in robotics, the execution of plans and policies created by these planners is not always straightforward, because autonomous robots deployed in open and dynamic environments undergo fluctuating environmental conditions, partial information, and uncertain execution times. On top of bare engineering issues, planner integration and usability requires reliable and verifiable execution frameworks. 

We propose AMPLIFIED, a complete toolchain to plan and execute in complex environments, with the goal to assess the quality of the integrated solution. AMPLIFIED is modular, thereby allowing the integration of community-made elements, from the decisional layer to low-level controllers. 
Building upon an antipoaching scenario, we illustrate how AMPLIFIED can be used to qualitatively evaluate different planners and the executability of their solutions.

The complete open-source code is available as a dockerized environment for reproducibility and easy deployment, with results updated as new use-cases, planners and execution frameworks are tested\footnote{\href{https://gitlab.com/webots_plugins/amplified_bringup}{\url{https://gitlab.com/webots_plugins/amplified_bringup}}}. Finally, a demonstration video showcasing the anti-poaching use-case, both in Webots and in a laboratory setting, is available\footnote{\href{https://youtu.be/znwcHL5m1a4?si=vWvNtmclAudmUi2h}{\url{https://youtu.be/znwcHL5m1a4?si=vWvNtmclAudmUi2h}}}.

\end{abstract}


\maketitle

\section{Introduction}

Robotics autonomous systems are increasingly deployed to perform crucial, complex, and often dangerous tasks  in a wide range of applications. The application domains go from environmental mapping and infrastructure management, to search-and-rescue, patrolling, and space exploration. These systems operate in inherently unstructured and dynamic environments, where uncertainty is the norm, not the exception. A mission plan that is valid and logically sound in a static model can easily falter in the face of real-world unpredictability, such as unforeseen obstacles, sensor noise, or partially observable dynamics of the environment. The unpredictability of the nature fundamentally challenges the reliability of autonomous robotic operations. 
Therefore, ensuring the dependability of robotic execution is a critical prerequisite for their successful autonomous deployment.

The guarantee that a robot can, in addition to formulating a correct plan, also robustly and successfully carry it out in the real world, has driven the evolution of robotic architectures towards increasingly complex systems. 
A common approach for assessing plan execution is to monitor the robot’s state and, when an unexpected situation arises at run time, trigger a replanning episode~\cite{ff-replan}. The principal limitation of the simplest replanning algorithms is the strong assumption that recovery from execution errors is always possible.
Therefore, the next step is to generate plans that are intrinsically robust to certain assumptions about the domain's behaviour, either by allowing to anticipate by observation catastrophic action executions before the fault occurs~\cite{Albore2004-Replanning}, or by being robust to a single fault~\cite{jensen2004fault} or multiple faults that might happen while the plan is being executed~\cite{Domshlak2013-FaultTolPlanning}.
Another common approach is to rely on a framework that provides architectural provable guarantees on the verifiability of plans or policies execution~\cite{Vemula2020-PlanExecProvGuarantees}. 
This is the line we tackle in this paper, where we take advantage of a skill-based approach within a hierarchical architecture~\cite{pedersen2016,Lesire2020,mayr2023skiros2}, where 
each layer represents the system and the environment at a different abstraction degree~\cite{gat1998three,Simmons1998}. Skills are, in this context, basic capabilities of the robot that can be shared with other robots with the same hardware configurations, promoting modularity and reuse across software architectures~\cite{Albore2023-Skillsets}. 
In hierarchical architectures, the information then flows in the framework from the higher layers hosting deliberative functions to the lower layers handling the peripherals, and backward in a  three-layer architecture composed of a deliberative, an executive and a functional layer, adopted within autonomous robotics to support the Sense-Plan-Act autonomous deliberation and execution cycle~\cite{gat1998three,ingrand2007}.


Nevertheless, integrating low-level functional modules such as actuator control for motors and servos, with high-level decision-making capabilities, like task planning, into a single, robust, and reliable software architecture remains a significant challenge~\cite{Lozano-Perez1986,Brooks1986}.
The difficulty arises from the abstraction gap between these layers: the high-level planner reasons in symbolic terms, while the execution layer represents the tasks in terms of continuous parameters, noisy sensor data and physical actuator commands. 
The decision layer functions expect execution and sensor response, adapted to its more abstract representation level, to validate and dynamically resynthesise its plans.
The execution layer, which manages task execution translating the abstract task or action into a specific, executable skill, requires sensor and actuators information to monitor the progress of the current task or action. Working within a unified framework will help formalize the abstraction of a given layer to a specific implementation in layers below, with a hierarchical complexity from the most abstract (decision) to most complete (functional) layers.

It is clear that a unified framework for robotic planning and execution needs to be carefully implemented in such a way it provides a robust pipeline of information flow between all the architectural layers, with a responsive world model that is continuously updated by the sensors feedback loop and queried by all higher layers. In particular, a benchmarking framework for a planning and execution for multi-agent systems must be able to intercept and inject data at every level of this architecture, in order to test the performance, usability, robustness, and dependability of the entire planning and execution toolchain, i.e. from automated planning based on symbolic domain models to responses at the level of low-level control and non-deterministic environmental behaviour.

We propose AMPLIFIED, a simulation toolchain designed to facilitate the integration of different modules addressing architectural issues discussed above by allowing researchers to test how well their planning and execution solutions bridge these gaps. We will present the default tools integrated within the toolchain and how they are connected to each other in a hierarchical structure, made modular using the ROS2 middleware~\cite{ROS2}. Through an antipoaching scenario, we illustrate how four different planners were integrated to plan and execute the mission and tested using the default toolchain. We devise a list of criteria we believe to be useful for interested users who aim to validate and compare their solutions.

The complete AMPLFIED toolchain is available as a dockerized environment. 
The main code elements used for the implementation of said planners and the execution of the created plans using the toolchain are available on Gitlab. The complete open-source code is available as a dockerized environment for reproducibility and easy deployment, with results updated as new planning and execution frameworks are tested\footnote{\href{https://gitlab.com/webots_plugins/amplified_bringup}{\url{https://gitlab.com/webots_plugins/amplified_bringup}}}. Finally, a demonstration video showcasing the anti-poaching use-case, both in Webots and in a laboratory setting, is available\footnote{\href{https://youtu.be/znwcHL5m1a4?si=vWvNtmclAudmUi2h}{\url{https://youtu.be/znwcHL5m1a4?si=vWvNtmclAudmUi2h}}}.

\section{Related Works}
\subsection{Benchmarking and standardization efforts in automated planning}

A significant effort from the automated planning community to standardize classical planners through a common Python API led to the creation of Unified-Planning (UP)~\cite{UnifiedPlanning2025}. 
UP allows to programmatically write PDDL domains~\cite{Ghallab1998-PDDL}, calling a selection of pre-implemented planning engines with various planning capabilities, and simulating or checking the validity of plans. A ROS2  bridge of UP, i.e. UP4ROS2, as well as some other earlier implementations of ROS or ROS2 bridge for AI planners, i.e. ROSPLAN and PlanSys2~\cite{Cashmore2015_ROSPLAN,Martin2021-PlanSys2}, have been made to tailor classical planning for robotic problems, and opened challenges with regards to the execution of plans by robots in uncertain environments. Ongoing efforts are made to integrate hierarchical planners and their input language HDDL~\cite{Holler2020-HDDL}, as well as non-deterministic planners, in UP.

The International Planning Competitions (IPCs) organised by the automated planning community aim to test and benchmark performances of different classes of planners, ranging from classical planning, numeric planning, hierarchical planning, as well as learning-based decision making~\cite{Taitler2024-IPC2023}. Planners are evaluated using a set of benchmarking problems that present different levels of challenges. Besides community-wide efforts, for non-deterministic (ND) planning, benchmarking of planners has been conducted by~\cite{Muise2024-PR2} when comparing their planning solution, PR2, to other pre-existing planners. The use of a dockerized environment allowed to easily install and run all presented planners. Nonetheless, some of the planners source code must be updated in order to be usable and tested within the docker container.

\subsection{Benchmarking of planning and execution frameworks}

Several efforts to benchmark the integrated planning and execution capabilities of algorithms have emerged.
SMART is a testbed environment designed to benchmark multi-agent path finding (MAPF) algorithms~\cite{Yan-et-al2025:SMART}. The environment accounts for realistic robot kinodynamics and uncertainties arising in the execution loop, thereby enabling  software-in-the-loop testing without the cost of extensive experiments involving real robots.
The Airlift Challenge~\cite{Delanovic-et-al2025:AirliftChallenge} introduced a planning problem for the International Planning Competition in 2024, together with a simulator to evaluate the planning-and-execution performance of submitted solutions. 
However, since SMART focuses mainly on MAPF, and the Airlift Challenge concentrates on multi-vehicle routing in delivery problems, they lack an integration of higher-level, task-based decision making with the planning and execution of low-level actions, of which path planning is typically only one component. 

\subsection{Integration issues for execution in robotic applications}

In UP, an execution bridge has been designed recently to execute computed plans and monitor the status of execution including the dynamics of the world state~\cite{UnifiedPlanning2025}. However, sensor noise or uncertainties arising from the world dynamics are not considered. Other frameworks like PlanSys2~\cite{Cashmore2015_ROSPLAN} can handle plan-replan based on dynamic observations, but do not offer a robust and verifiable execution. ND planners presented in the work of~\citeauthor{Muise2024-PR2} can directly handle uncertain environments and action outcomes, but are yet to be implemented in a standardized framework. This leads to integration issues, such as output plans being written in a different format by each ND planner, requiring additional efforts to make them interchangeable within the same framework.

Other planning solutions such as contingent planners propose to consider sensing actions to tackle partial state observability in planning, for instance CPOR~\cite{Maliah2022-CPOR} or SDR~\cite{Brafman2012-SDR}, both integrated in UP. These  contingent planners do not consider non-deterministic action effects, which prevents to properly model actions that can fail during their execution. 
For instance, in a navigation problem, traversability issues that can only be assessed during execution should ideally be modelled. 

The presented toolchain, AMPLIFIED, aims at highlighting and solving such integration and execution issues, by providing means for researchers and developers to test their tools in a complete robotic toolchain to evaluate and  benchmark their solutions against others.
More importantly, with AMPLIFIED we intend to provide a way to qualitatively compare planning and execution solutions to encourage good software practices, integrability and usability of the tools as a complement to quantitative benchmarking that focuses only on evaluating planners' performance, while in many robotics use cases, slight increase in performance is negligeable before latency arising from other aspects.

\section{The AMPLIFIED Toolchain}

In this section, we present AMPLIFIED as a toolchain for planning and execution that can be used off-the-shelf for assessing the quality of the integrated plan solutions. The toolchain integrates pre-existing tools in a verifiable hierarchical architecture that natively supports the Sense-Plan-Act autonomous deliberative and execution cycle. We first present the pre-existing tools, before describing how they connect to each other within the AMPLIFIED toolchain.

\subsection{Background}

\subsubsection{AMPLE as the decision layer}

For the decision layer of the toolchain, AMPLE -- AnytiMe PLanning and Execution framework~\cite{Chanel2019-AMPLE} -- has been integrated for (online) solving and executing dynamic problems. The execution loop of AMPLE integrates (re)planning strategies, calling the planner and executing the plans. AMPLE execution strategies can be sequential -- waiting for action execution to stop before (re)planning -- or proactive -- by planning for alternatives (i.e. anticipating for future or prioritized possible states, or for each possible outcomes) while executing actions. 

\subsubsection{Skill-based execution layer}

For the executive layer, we adopt the skill-based architecture developed by~\citet{Albore2023-Skillsets}. Using a domain specific language (DSL) called Robot-Skills Language, each robot behaviour is specified through a \textit{skillset}: a set of modular, parametrized elementary capacities called \textit{skills}~\cite{pedersen2016}, and a set of \textit{resources}, abstracting the functional layer using finite state-machines.
Elementary skills can be regrouped in composite skills~\cite{Pelletier2025-RLComposition}, also specified in Robot-Skills Language, following patterns such as sequences, parallels or race.
Elements of the skillsets and composite skills can be translated to Petri net models~\cite{Pelletier2022-SkiNet, Pelletier2025-RLComposition}, allowing model-checking of behaviours. Both skillsets and composite skills are then used to automatically generate partial or complete controller codes as ROS2~\cite{ROS2} packages, that can be then easily deployed in robotics applications.

\subsubsection{Online database}

AUSPEX-KNOW~\footnote{\href{https://github.com/UniBwM-IFS-AILab/AUSPEX-KNOW}{\url{https://github.com/UniBwM-IFS-AILab/AUSPEX-KNOW}}} is a knowledge base module initially developed for a multi-UAV planning and execution framework~\cite{Doeschl-et-al2025AUSPEX}. By leveraging Valkey\footnote{Valkey is an open-source community fork of Redis: \url{https://github.com/valkey-io}}, which is primarily a key-value store but can be extended through plug-ins that support document-like JSON data, AUSPEX-KNOW stores a representation of the current world state using two types of knowledge elements:
\begin{itemize}
    \item \textbf{Key-value pairs}, for encoding individual state variables and their current values.
    \item \textbf{Frames}~\cite{minsky1974framework}, for structured, slot-based representations of entities and their attributes. 
\end{itemize}
By using Valkey as its database, which is an in-memory database, i.e., all data are stored in RAM, enabling quasi-real-time data access.
On top of the Valkey-based storage, AUSPEX-KNOW provides interfaces for inserting, querying, updating, and deleting knowledge elements (i.e., complete frames, individual slot values, and key-value pairs). These functions are exposed as ROS2 services, with queries or target locations for insertions and updates being expressed using JSONPath. Coupled with a schemaless NoSQL design, AUSPEX-KNOW can be easily adapted for integration with existing planning frameworks. Additionally, AUSPEX-KNOW provides an automated knowledge collector to update the world state by listening to a configurable set of ROS2 topics, and storing or updating the relevant message content in the corresponding frames.

\subsection{AMPLIFIED: a layered and modular ROS2-based simulation toolchain for robotics}

Using the pre-existing tools previously mentioned, AMPLIFIED comes with default hierarchical components for running autonomous robotic missions, 
made modular thanks to the ROS2 middleware.
For software-in-the-loop implementation, autonomous agents and the environment in which they act can be simulated. The Webots ~\cite{Webots04,WebotsWebsite} is a viable simulator for this purpose, given its lightweight design and its ability to easily support multi-robot applications in large-scale environments. Deployment was also prepared for IsaacSim/Pegasus~\cite{Jacinto2024-Pegasus} for realistic simulations.

\begin{figure*}[h]
\centering
\includegraphics[width=0.7\linewidth]{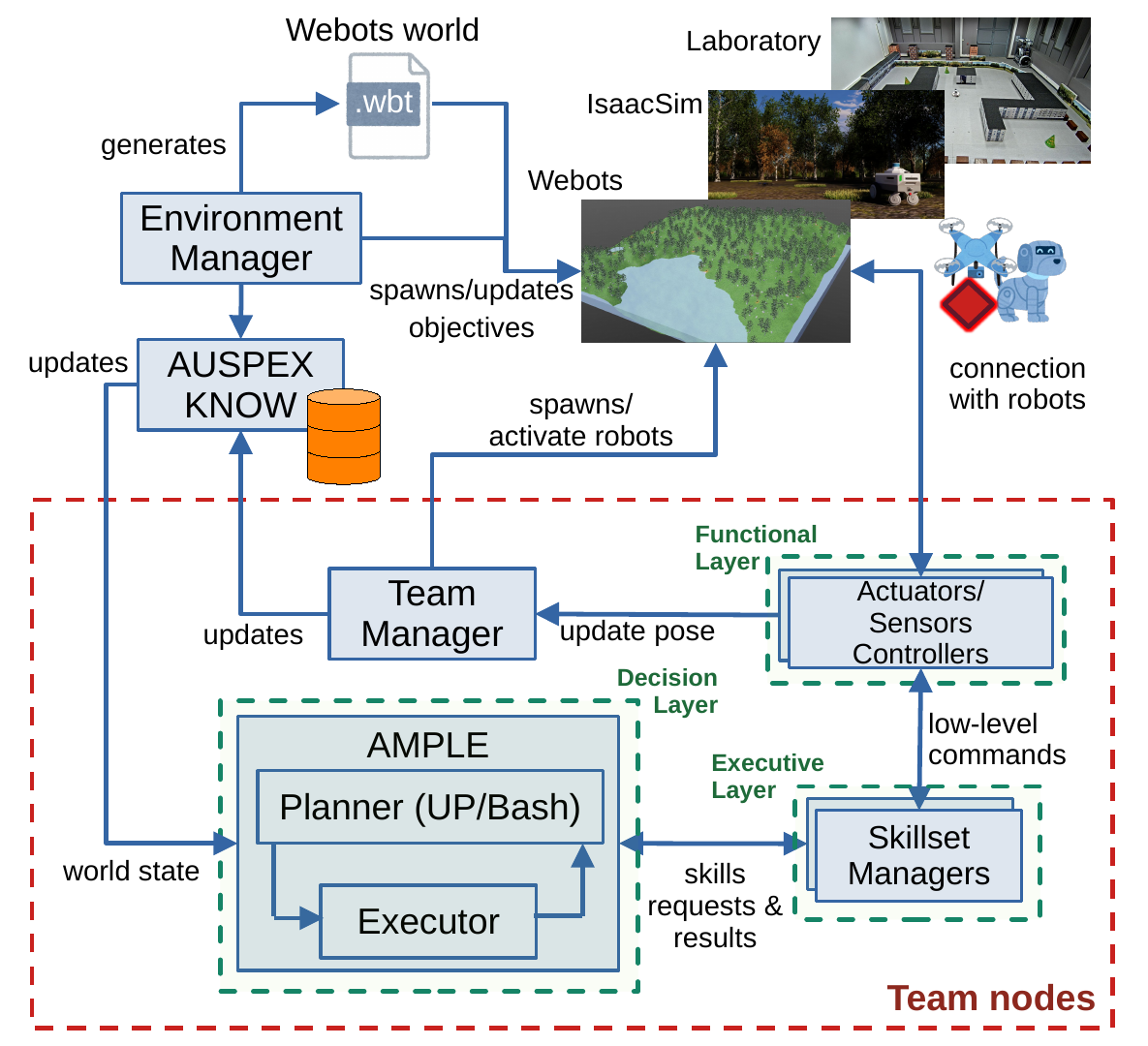}
\caption{Decision, executive and the functional level of the AMPLFIFIED simulation, planning and execution toolchain. (Blue boxes represent ROS2 nodes.)}
\label{fig:simulation_pipeline}
\end{figure*}

The AMPLIFIED toolchain is illustrated in Fig.~\ref{fig:simulation_pipeline}. The environment manager is responsible for creating a randomly generated Webots world, spawning objectives and updating AUSPEX-KNOW with knowledge about the environment. The team manager is responsible for spawning the robots and update AUSPEX-KNOW with knowledge about their states. An AMPLE node is responsible for the decision layer of one or more robots. AMPLE will periodically query for information from AUSPEX-KNOW to create the input planning problem and modify it at runtime as the database is updated. Finally, for each robot, a skillset manager serves as the execution layer for AMPLE to execute the plan. Skillset managers then call the functional layer, which are connected to the sensors and actuators~\footnote{ROS2 launch parameters and JSON configuration files are used to customize each module, with the AMPLIFIED launch script \texttt{`launch/amplified.launch.py`}.}. 

\subsection{From decision layer solutions to formal execution guarantees}

In order to reliably perform the actions within the plan created by the decision layer, a skill-based executive layer, or \textit{skillset}~\cite{Albore2023-Skillsets} for each robot and their formal models~\cite{Pelletier2022-SkiNet} have been implemented into the toolchain. The decision layer can rely on this variety of pre-defined behaviours to execute plans, either by directly using elementary skills, or by leveraging composite skills~\cite{Pelletier2025-RLComposition}, i.e. \textit{macro}-skills that run multiple elementary skills in patterns, such as sequences, parallels, races, conditional executions, loops, and so on. These composite skills will allow to integrate behaviours such as local recovery behaviours to faults and failures, parallel skills execution or punctual human teleoperation. Otherwise, these behaviours can greatly increase the complexity of the planning problem to be solved by the decision layer.

On top of giving access to more complex behaviours, the execution of elementary and composite skills leads to clearly defined results, which can be leveraged for non-deterministic planning or online (re)planning approaches. For instance, a composite skill for moving a robot can end in a success, having arrived to the destination, or a failure, despite local recovery behaviours such as finding alternative paths or backtracking. These two results can therefore be integrated in the decision layer, as non-deterministic outcomes for an action, or in online (re)planning to prepare alternative plans for each result. Defining more than one success and failure can help refine the decisions taken, making the preparation and use of the decision layer simpler, but also make the validation process easier if plans have to be approved by a human operator before execution.

\subsubsection{Example of robust execution of elementary behaviors}

To illustrate this section, we will use the movement action of the UAV as implemented in AMPLIFIED. To move the UAV to a new position, the decision layer could directly request the execution of the elementary skill \texttt{go\_to\_waypoint} (see Lst.~\ref{lst:skill_goto}), which is part of the skillset used as the UAVs execution layer. Resources in the skillset are used to model the UAV authority, flight status, motion status and battery level, which allow to constraint the execution of the skill. However, in order to integrate local recovery behaviours and automated deployment regardless of the current UAV status, a \textit{move\_uav} sequence composite skill was used, as shown in Lst.~\ref{lst:robust_goto}, running elementary skills to change the UAV status if necessary (\texttt{ask\_authority}, \texttt{capture\_origin} and \texttt{takeoff}, l.9 to 11) before moving (\texttt{go\_to\_waypoint}, l.12). For instance, if the robot was on the ground at the moment of receiving the order to move, it will first take off, while if the skill \texttt{go\_to\_waypoint} had been called directly, a precondition failure would have occurred, as the skill requires to be in air to execute (Fig.~\ref{lst:skill_goto}, l.7). Then, if the movement skill fails, it is attempted again (l.13 to 15), and if both fail, the sequence returns a failure, otherwise it returns a success. The decisional layer will then use the \texttt{move\_uav} composite skill to execute UAV movements within the generated plans.

\begin{lstlisting}[
    float=ht,
    language=robotLanguage,
    basicstyle=\fontsize{8}{10}\selectfont,
    captionpos=b,
    caption={Skill \texttt{go\_to\_waypoint} from the UAV skillset, written in the Robot-Language DSL~\cite{Albore2023-Skillsets}.},
    label={lst:skill_goto}
]
skill go_to_waypoint {
    input { target : Waypoint }
    output { position : Waypoint }
    precondition {
        not_moving : motion == Free
        has_authority: authority == Skill
        in_air : flight_status == InAir
        bat_critical : battery != Critical
    }
    start { motion -> Used }
    invariant {
        in_control { guard motion == Used }
        has_authority {
            guard  authority == Skill
            effect motion -> Free
        }
        in_air {
            guard flight_status == InAir
            effect motion -> Free
        }
        bat_critical {
            guard battery != Critical
            effect motion -> Free
        }
    }
    progress {
        period 1.0
        output distance: Float
    }
    interrupt {
        interrupting true
        effect motion -> Free
    }
    success arrived { effect motion -> Free }
    failure not_arrived {
        effect motion -> Free
    }
}
\end{lstlisting}

\begin{lstlisting}[
  float=*ht,
  caption={Robust composite skills to improve the elementary movement skill of the UAV and encapsulate recovery behaviors.},
  label={lst:robust_goto},
  language=robotLanguage,
  numbers=left,
  captionpos=b,
  basicstyle=\fontsize{8}{10}\selectfont]
sequence move_uav {
    robot {
        uav_ranger: uav_ranger
    }
    input {
        waypoint: Waypoint
    }
    body {
        ask_auth { uav_ranger.skills.ask_authority() success.ok, failure.pre_fail__no_authority }
        capt_orgn { uav_ranger.skills.capture_origin() success.ok }
        take_off { uav_ranger.skills.takeoff() success.in_air, failure.pre_fail__on_ground }
        goto { uav_ranger.skills.go_to_waypoint(waypoint) success.arrived }
        if ( goto.failure.not_arrived ) {
            goto_retry { uav_ranger.skills.go_to_waypoint(waypoint) success.arrived }
        }
    }
}
\end{lstlisting}

\subsubsection{Formal model of the decision layer generated plans}

The formal models of the execution layer (composite and elementary skills) can be used to verify the generated plans via model-checking before the execution, as done in~\cite{Pelletier2025-FormalNDPlans}. If the plan or policy calculated by the decision layer can be translated into a composite skill, then a formal model of the composition including each robot involved in the plan is produced, allowing thereby a feasibility check given the current state of the robots before execution.

More precisely, for each robot involved in the mission, a Petri net of its executive layer is deployed online, following the changes in the skillsets (skills executions, resources status changes)~\cite{Pelletier2023-SkiNetLive}. Composite skills also have a Petri net model, which hierarchically calls the skillsets Petri net models. Combined, these Petri nets allow for the a-priori and online model-checking of behaviors generated by the decision layer written as composite skills.

\begin{figure*}[t]
\centering
\includegraphics[width=0.7\linewidth]{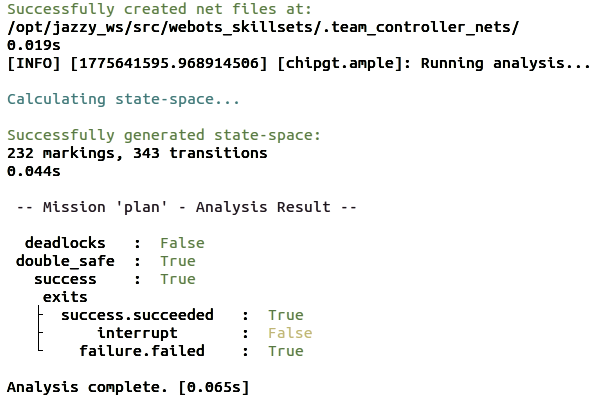}
\caption{Example of model-checking results from analysing a generated plan before execution, using the Petri net models of the plan and the execution layers of the robots.}
\label{fig:skinet_ample}
\end{figure*}

For instance, Lst.~\ref{lst:mission_compo} provides an example of a sequential plan generated by the decision layer and written as a composite skill. The sequence will hierarchically request the execution of the UGV and UAV movement composite skills (l.\ref{lst:l:move_ugv} and \ref{lst:l:move_uav}), or can request composite skills involving both at the same time (such as a parallel action, l.\ref{lst:l:disarm_combined}). The generated Petri net model of the sequence also hierarchically calls the Petri net models of the requested actions (composite skills and the elementary skills), and can be model-checked in order to verify its feasibility. One of the reachability properties analyzed systematically is whether or not the plan can be successfully executed, i.e. the place of the plan composite Petri net model that represents the success result can be reached from the initial marking. If true, the execution of the plan can be successful. If false, it means that an action will inevitably fail during the sequence.
Fig.~\ref{fig:skinet_ample} shows an example of this systematic analysis output ran after each generated plan, with Petri net state-space information and analysis results, such as the presence of deadlocks, one-safeness, mission results reachability. User-defined safety properties written using temporal logic can also be checked, as showcased in ~\cite{Pelletier2025-RLComposition}.

\begin{lstlisting}[
  float=*ht,
  caption={Decision layer generated plan as a sequence composite skill.},
  label={lst:mission_compo},
  language=robotLanguage,
  numbers=left,
  captionpos=b,
  basicstyle=\fontsize{8}{10}\selectfont]
sequence plan {
    robot {
        r_ground: ugv_ranger
        r_air: uav_ranger
    }
    input {
        area_00_l_00: Waypoint
        area_00_objective_00: Objective
    }
    body {
        action_0 { move_ugv[r_ground](area_00_l_00) success.any } °\label{lst:l:move_ugv}°
        action_1 { move_uav[r_air](area_00_l_00) success.any } °\label{lst:l:move_uav}°
        action_2 { detect_trap[r_air](area_00_objective_00) success.succeeded }
        action_3 { disarm_trap_combined[r_air,r_ground](area_00_objective_00) success.succeeded } °\label{lst:l:disarm_combined}°
        ...
    }
}
\end{lstlisting}

While a complete reliable planning framework would integrate such verification results to calculate alternative plans that avoid safety violations, the scope of this work is limited to the formalization of the pipeline for plan validation via model-checking; the subsequent generation of alternative plans is not addressed here. On top of this, model-checking is limited by the expressiveness of the Petri net models used, where metrics from the functional layer are abstracted by discrete resources in the skillsets, and changes in resources status is arbitrarily triggered during state-space analysis.


\subsection{AMPLE execution strategy}

At the top level of the toolchain, AMPLE runs an execution strategy loop, querying the planner and exe\-cu\-ting the obtained plans with the executor. Users who have implemented their planners or executors as separate ROS2 nodes can modify the AMPLE code to call their tools using ROS2 interfaces instead.

For the execution loop, AMPLE can adopt different strategies, such as sequential execution, or more proactive strategies, by preparing alternative plans for each action outcome when executing ND actions~\cite{Chanel2019-AMPLE}.
By default, the current implementation of AMPLE follows a sequential pattern given in Lst.~\ref{lst:ample_exec_loop}: first, the planning domain is loaded (l.\ref{lst:lb:load_d}) and the planning problem is initialized based on the current world state queried from AUSPEX-KNOW (l.\ref{lst:lb:load_p}). More precisely, the planning problem is written as a PDDL or HDDL problem file, from a template given by the user. These templates are Python string templates, where keywords in the template are replaced by values from a Python script. For instance, for every robot, location and objective in the database, a corresponding PDDL predicate is added to the problem file~\footnote{Such templates can be found in the \texttt{`templates`} directory of the Gitlab repository, and examples of the population methods \texttt{update\_problem\_template} of the AMPLE Python class, can be found in the Python scripts under the \texttt{`planners`} directory. The PDDL/HDDL domains are not modified during execution.}.

Once the problem is generated, the planner is called with the PDDL/HDDL domain and problem files (l.\ref{lst:lb:plan}). If the planner finds a plan, it is returned as a Python dictionary detailing each plan step. This plan can be transformed into a composite skill (l.\ref{lst:lb:compo}) for model-checking and analysis purposes before its execution (l.\ref{lst:lb:analyse}), using the skillset models of the robots involved in the plan. Then, this plan is passed to the executor (l.\ref{lst:lb:exec}). Depending on the outcome, \texttt{Success} or \texttt{Failure} will be returned. In case of \texttt{Success}, i.e. the executor reached the end of the plan steps without issues, the loop stops (l.\ref{lst:lb:end}) until a different mission is loaded through new domain and problem instances. In case of \texttt{Failure}, the loop starts over for replanning, with the updated problem.\\

\begin{lstlisting}[language=python,captionpos=b,basicstyle=\small,caption={The default AMPLE execution strategy.},label={lst:ample_exec_loop},escapechar=|]
while True: 
    domain  = load_domain(domain) |\label{lst:lb:load_d}|
    problem = load_problem( |\label{lst:lb:load_p}|
        problem_template, database
    )  
    sol = plan(  |\label{lst:lb:plan}|
        domain,problem
    )
    if sol is None:
        break 
    sol_compo = to_composite(sol) |\label{lst:lb:compo}|
    self.analyze_plan( |\label{lst:lb:analyse}|
        sol_compo,robot_skillsets
    )
    result = self.execute(  |\label{lst:lb:exec}|
        sol, sol_compo, robot_skillsets
    )
    if result is Success: |\label{lst:lb:end}|
        break
\end{lstlisting}

\subsection{Modularity of AMPLIFIED}

\begin{figure*}[h]
\centering
\includegraphics[width=0.8\linewidth]{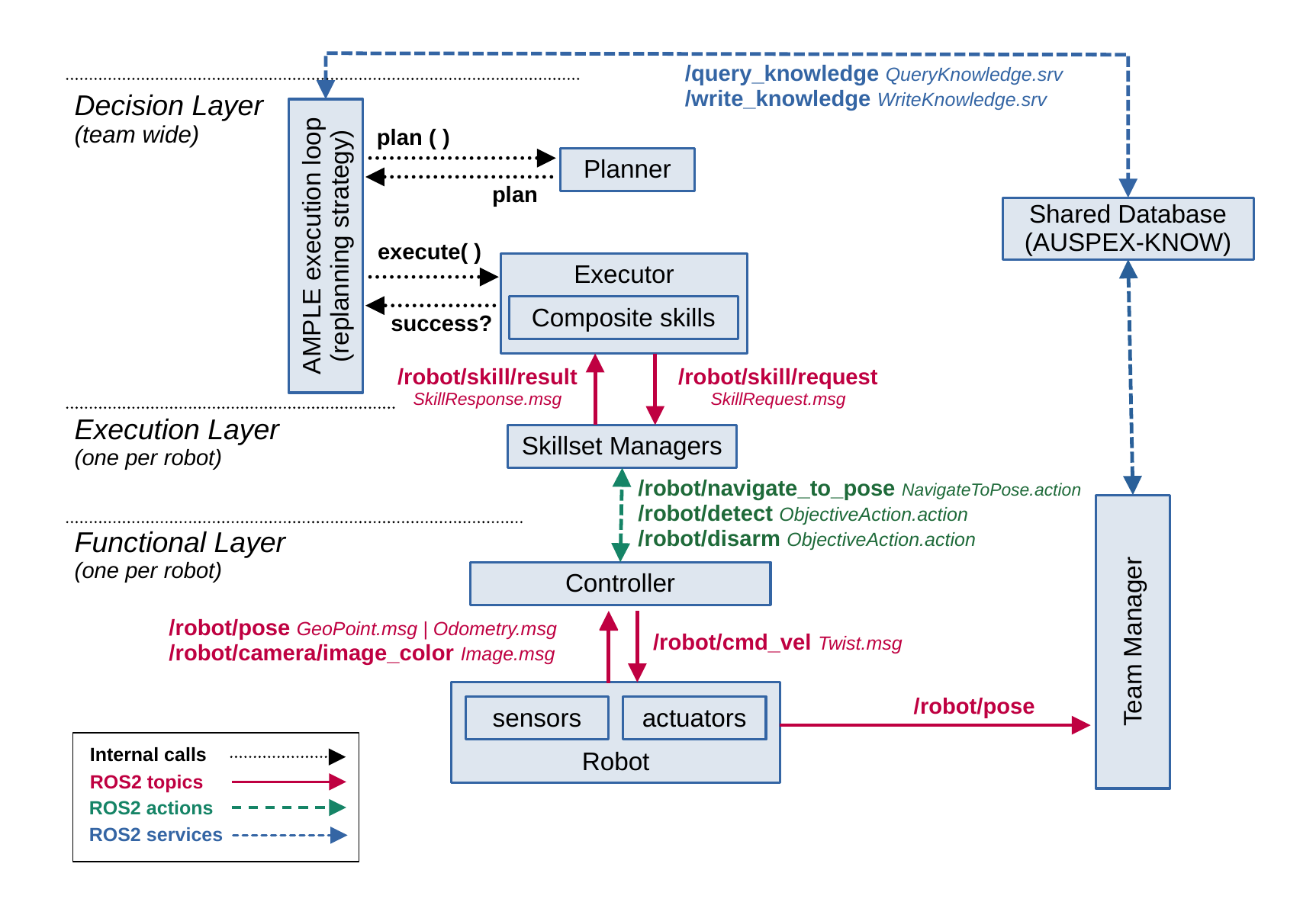}
\caption{Function calls and ROS2 inputs/outputs of the AMPLIFIED toolchain.}
\label{fig:toolchain_io}
\end{figure*}

Thanks to the ROS2 middleware~\cite{ROS2}, the architecture of AMPLIFIED is modular, as illustrated in Fig.~\ref{fig:toolchain_io}, which details the input and output ROS2 interfaces of the team nodes from Fig.~\ref{fig:simulation_pipeline}. The hierarchical aspect of the architecture goes from top to bottom, with the AUSPEX-KNOW database and team manager running in parallel:
\begin{itemize}
    \item The decision layer, at the top, handles the AMPLE instance. AMPLE calls the planner given the global context (team state and environment state) as queried from AUSPEX-KNOW. The planner, as well as the executor in charge of requesting elementary skills execution from the execution layer of each robot, are also part of the decision layer. Planner and executor interfaces are directly called through the code of the AMPLE class methods, and are not through ROS2 interfaces, as none of the tested planners had a native ROS2 interface, and UP is well integrated in Python. Information about planning and execution status are sent back to AUSPEX-KNOW for monitoring.
    \item The middle execution layer handles the skillset managers of each robot, handling skill execution requests and sending the results, while providing a formal model of the robots behaviors. Skill execution will wrap the ROS2 actions available in the functional layer by adding constraints on their execution based on abstract resources (such as battery level, motor or sensor states, etc).
    \item The bottom functional layer will integrate low-level control for sensors and actuators, through basic ROS2 topics for position, camera and motor commands.
    \item The team manager serves as a high-level module to monitor each member of the team and send basic status informations to AUSPEX-KNOW.
    \item Finally, AUSPEX-KNOW runs as a shared database between each team for multi-teams scenarios. The Valkey database integrated in AUSPEX-KNOW can then be accessed through HTTP requests, in order to access data through hardware that cannot use ROS2 (such as mobile devices or web applications).
\end{itemize}

The ROS2 interfaces allow the swapping of each component, bypass them or extend the AMPLIFIED architecture, as long as the ROS2 interfaces stay compatible. All layers and modules can also be centralized or decentralized based on the computing capabilities of the robots. For instance, the execution and functional layer can be embedded in each robot, while the other modules run on a centralized computer. However, the current architecture can only handle centralized planning and execution.


\subsubsection{Example of modularity for the functional layer}

For instance, the modularity of the functional layer was tested using three navigation modules, with increasing complexity, but keeping the same ROS2 interfaces, namely:
\begin{itemize}
    \item \sloppy A simple, straight line \texttt{move\_to} package: when receiving a ROS2 action request through the \texttt{\textbackslash robot\textbackslash navigate\_to\_pose} interface. The module listens to the ROS2 topic \texttt{\textbackslash robot\textbackslash odom} to get the robot position, and sends velocity commands in the ROS2 topic \texttt{\textbackslash robot\textbackslash cmd\_vel} for the robot to reach the target destination in a straight line, without obstacle detection or path planning.
    \item An a-priori path-planning module, integrating the work of Aldao et al.~\cite{Aldao2025-UAVTrajOptim,Aldao2026-DLPathPlanning}, where an offline mesh of the environment is used to perform 3-dimensional path planning. The modules computes a sequence of waypoints to reach the destination, avoiding obstacles present in the mesh. The offline mesh is generated directly from the Webots simulation, or, for real-life outdoor mission, could be a LIDAR mesh of the terrain to be explored. However, it does not integrate online obstacle detection. 
    \item Nav2~\cite{Macenski2020-Nav2}, which integrates a complete path planning, localization and obstacle-avoidance toolchain for ROS2. In order to use it, however, an additionnal lidar sensor had to be added to the robots in Webots, which would output a \texttt{\textbackslash robot\textbackslash scan} ROS2 topic for Nav2 to perform localization, mapping and obstacle avoidance.
\end{itemize}

\subsubsection{Example of modularity for the decision layer}

The implementation of AMPLE for the decision layer was made modular through customizable Python classes: the core AMPLE module, the AMPLE-Bash planning module for shell-based planners, and the AMPLE-UP planning module, used to call planners compatible with the UP framework. When using AMPLE-Bash, users will indicate, through a ROS2 parameter, the command to run the planner, which will be executed as: "\texttt{planner domain.pddl problem.pddl solution.json}". The JSON solution file should be an And-Or tree like structure, which will be used for creating the generated plan composite skill, run the model-checking and generate the controller code to run the plan, as detailed in ~\cite{Pelletier2025-FormalNDPlans}. For AMPLE-UP, the planner is either automatically selected by UP based on the PDDL domain definition, or the use can specify a planner to be used, through a ROS2 parameter.

Users can modify the way the planner is called by changing the \texttt{plan} class method of the AMPLE class, and the way the generated plan is executed by changing the \texttt{execute} class method. Users may also have to change how to update the problem instance using the latest world model data queried by AMPLE from the AUSPEX-KNOW database~\footnote{Various examples of such custom implementations are available in the `\texttt{planners}` directory of the Gitlab repository, as used for the planner demonstrations, Sec.~\ref{sec:use_case_results}.}.

\subsubsection{Moving from simulation to real-life deployment (Sim2Real)}

Finally, the modularity of AMPLIFIED was tested by attempting to move from simulated scenario to real-life laboratory settings. Some of the tested robots had only low-level ROS2 interfaces ready and were deployed with Nav2, while others already had in-house navigation modules with \texttt{navigate\_to\_pose} ROS2 actions. In general, tuning Nav2 properly for the real robots was the main issue, with little to no modifications necessary to run AMPLIFIED. The main change came from modifying the environment manager from Fig.~\ref{fig:simulation_pipeline} in order to work with real-life objectives.

\section{Example Use-Case, Evaluation Criteria and Results Using AMPLIFIED}
\label{sec:use_case_results}

In this section, we show how AMPLIFIED can be used to assess planners intended for solving patrolling problems in an antipoaching scenario. We consider four different planners and their respective execution strategies. We then propose qualitative criteria to be considered when using AMPLIFIED to evaluate and compare planning solutions, execution solutions, or complete frameworks that can handle both, such as AMPLE.

\subsection{Implemented use-case: antipoaching scenario}

\begin{figure*}[h]
\centering
\includegraphics[width=0.6\linewidth]{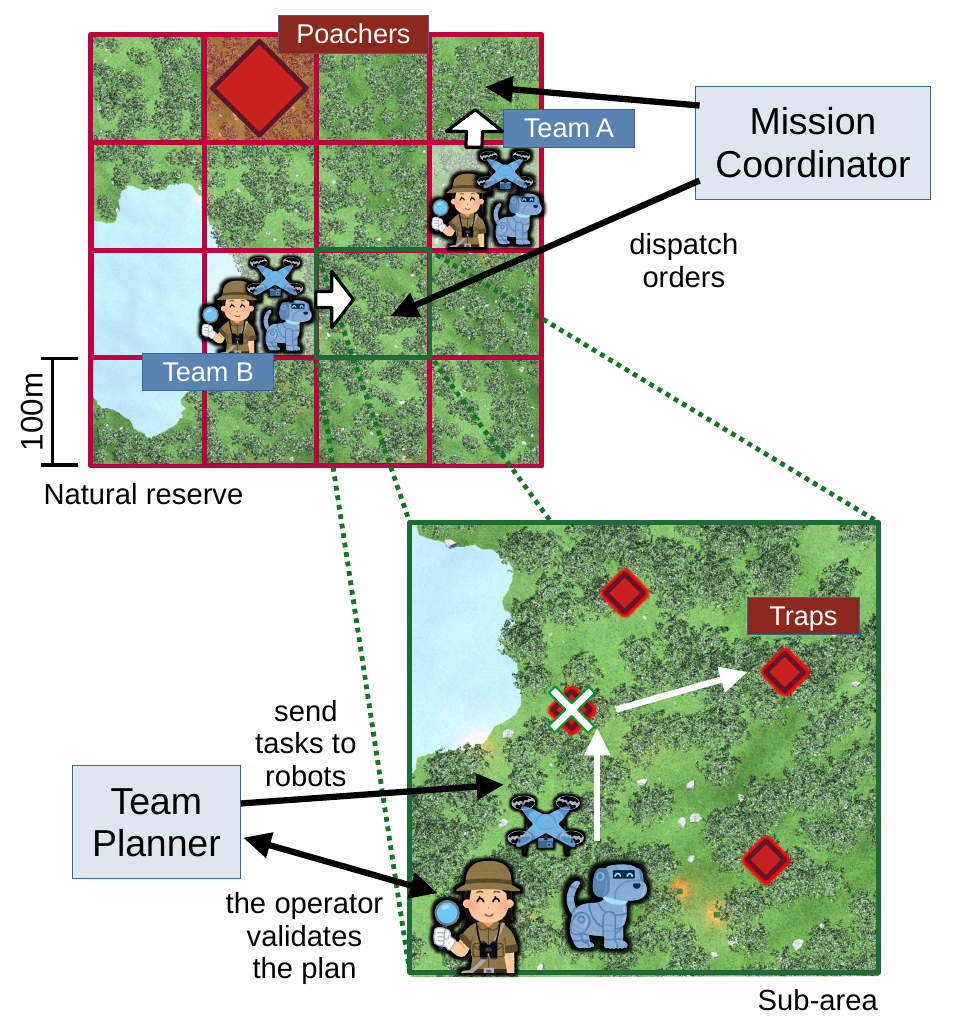}
\caption{The antipoaching problem is tackled on two scales: a global scale with multiple teams and poachers, and a local scale where team members disarm snares for example.}
\label{fig:chipgt}
\end{figure*}

The use-case implemented in the present work is based on the antipoaching scenario proposed by~\citet{Kiam2022-ChipGT}. In this scenario, heterogeneous teams of human rangers and robots explore a natural conservation area to find and neutralize poacher snares (or \textit{traps}). In order to tackle the large scale problem, ~\citet{Kiam2022-ChipGT} propose to separate the planning problem in two scales, global and local, as illustrated in Fig.~\ref{fig:chipgt}. Here we  adopt the same idea. In detail, at the global level, the conservation area is represented as a grid where teams and poachers evolve as players. Coordination mechanism at the global level aims at finding the best next macro-actions for the teams (e.g. areas or grid cells to visit) to stop poacher activity, either by capturing the poachers, by disarming the deployed snares, or by spotting camp sites and leftovers from the poachers, etc. The entity in charge of this global scale coordination is called the \textit{oracle}. At the local scale of each grid cell, the heterogenous team has to achieve such prescribed macro-actions by translating them into tasks to be assigned to each agent of the team. The tasks consist usually in finding and neutralizing specific objectives. When the tasks are completed in an area, feedback is sent to the \textit{oracle} (e.g. the number and types of objectives found and neutralized), so that the \textit{oracle} can decide on the next macro-actions.

\begin{figure*}[h]
\centering
\includegraphics[width=0.6\linewidth]{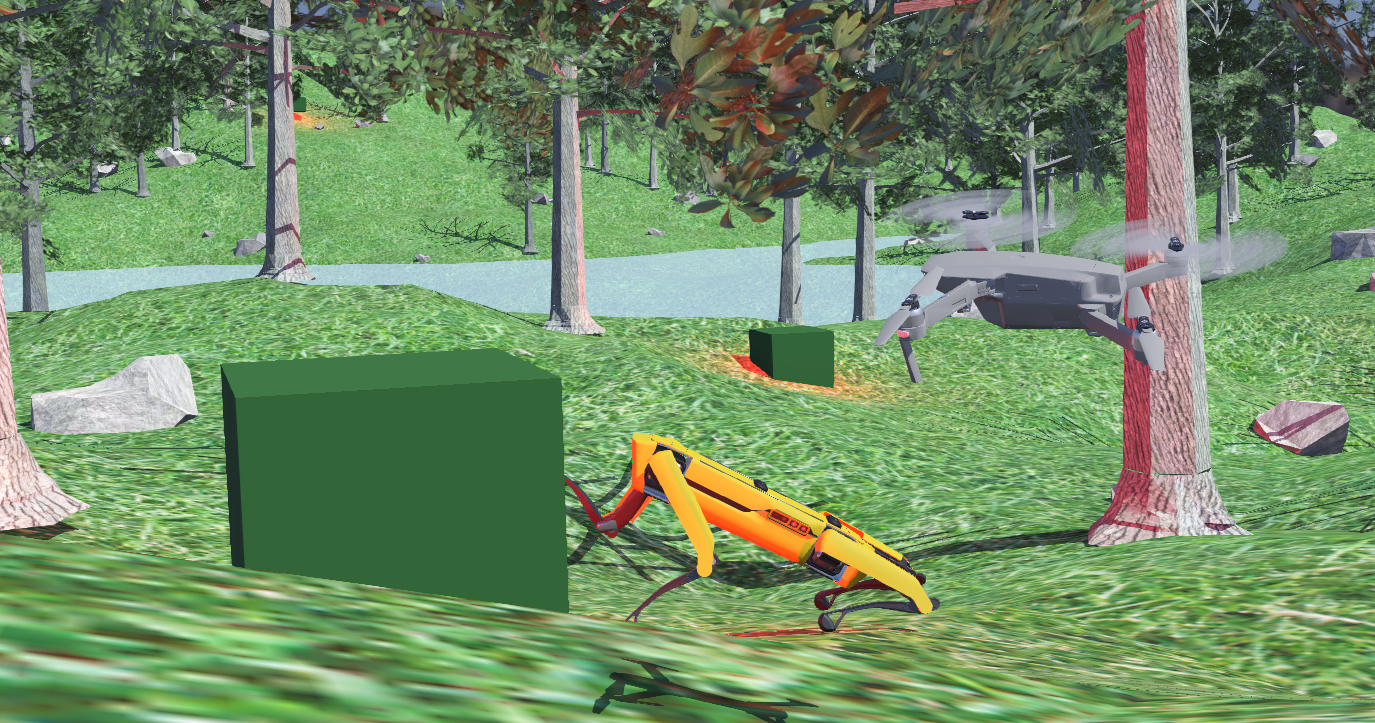}
\caption{Webots simulation of the antipoaching scenario. Robots are deployed in a forest, with poacher snares modelled as green cubes to be disarmed.}
\label{fig:chipgt_webots}
\end{figure*}

In the present work, we focus on tackling the problem at the local scale. The environment manager from Fig.~\ref{fig:simulation_pipeline} randomly generates a forest with trees, rocks and lakes, and spawns poacher snares, which are considered as an abstract objective (modelled by green cubes in Webots, Fig.~\ref{fig:chipgt_webots}). 
Neutralising a snare requires the intervention of specialised agents depending on their types: \textit{ground}, \textit{air} or \textit{combined}, i.e., a combination of both ground and air agent. We consider false detections as well, where a possible snare is detected but a close-up inspection confirms a false detection. The \textit{disarm} procedure is an abstract action that changes the state of a snare from armed to disarmed.

\subsection{Implemented planners and their execution}

To present the planning and execution test toolchain, four planners have been integrated into AMPLE, in order to compare  usability, as well as integration and execution criteria. While comparative studies from the literature focus primarily on quantitative benchmarking, showing information as planning time and state-space exploration capabilities, evaluating \emph{planning and execution as a whole} requires the consideration of the -- often disregarded -- critical integrability, usability and plan quality~\footnote{The implementation of the executor for each planner can be found in the \texttt{`planners`} folder of the AMPLIFIED Gitlab repository, and both simulated and real-life experiments are showcased in the accompanying video.}. 

\subsubsection{Classical and HTN Planners with Online Replanning}

The problem is modelled using PDDL~\cite{Ghallab1998-PDDL}, with each robot having a \texttt{move} action, a \texttt{detect} action for the UAV to spot the snare type, and a \texttt{disarm} action for each snare type. 
In the initial problem, all the snares are assumed as \textit{combined} type, i.e. both agents are needed to disarm them. Users can adapt the PDDL domain with different planning paradigms and let UP determine the appropriate planner. For the currently implemented PDDL domain, Fast Downward (FD)~\cite{Helmert2006_FD} is selected by UP~\footnote{The domain and problem PDDL files are available under the \texttt{`pddl`} directory.}.

For the execution of the sequential plans obtained with FD, a very naive \textit{match} function is implemented and used for demonstration: it associates a composite skill from the execution layer to each step of the plan, and waits the result to replan if necessary.

\begin{figure*}[h]
\centering
\includegraphics[width=0.5\linewidth]{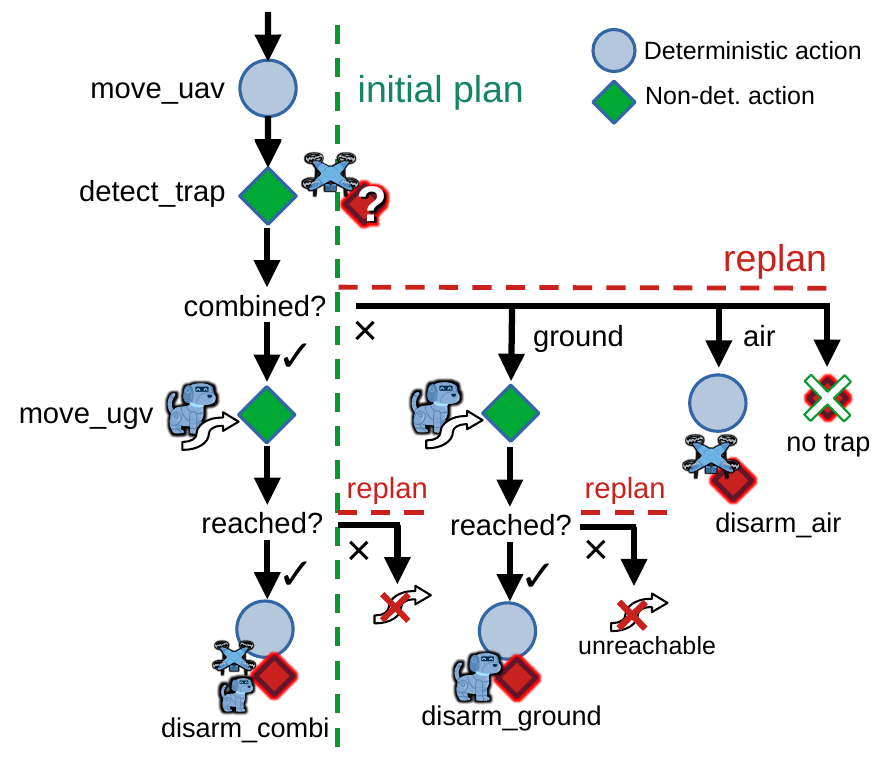}
\caption{Classical planners will output a plan as a sequence of actions. Each ND action will therefore require replanning if the initial hypothesis is not respected.}
\label{fig:plan_replan}
\end{figure*}

In order to handle the non-deterministic outcomes of the plan actions executed, for instance if the \texttt{detect} action finds a different snare type than the initially assumed \textit{combined} type, or to account for the possibility that the UGV \texttt{move} action fails, online replanning is implemented, as illustrated in Fig.~\ref{fig:plan_replan}. The PDDL problem is dynamically rewritten, using a template and based on the world knowledge from AUSPEX-KNOW as well as the effects of the plan actions previously executed. For instance, finding an \textit{air} type snare after the detection action aborts the current execution, then a newly generated PDDL problem with the corrected snare type is set, a replan is triggered using UP, to start the execution loop again. Specifically for each snare, given the three different snare types,  two replanning instances are required in the worst case.

A hierarchical planner has also been implemented for demonstration, which integrate domain expert knowledge to explicitly describe the methods for each task decomposition outcome. The PANDA planner~\cite{Holler2021-Panda} was implemented using AMPLE-Bash, calling the planner using a shell subprocess rather than UP, and the domain and generated PDDL problems have been adapted for Hierarchical Task Network (HTN) planning using HDDL~\cite{Holler2020-HDDL}. The hierarchical tasks added to the domain are as follows: a \texttt{task\_clear\_loc}, which uses the UAV \texttt{move} and \texttt{detect} actions, before calling the \texttt{task\_disarm}. This last task is decomposed into four methods, one for each type of snare: one empty method if the snare was a false detection, one to \texttt{disarm} using the UAV for \textit{air} snare type, one that uses the UGV \texttt{move} and \texttt{disarm} for \textit{ground} snare type, and a similar one but that uses the combined \texttt{disarm} action for the \textit{combined} snare type.

For the executor, the implementation is identical to the one used for FD, since the plan is given as a sequence of primitive actions which are the same between the PDDL and HDDL domains.~\footnote{The domain and problem HDDL files used for PANDA are available under the \texttt{`hddl`} directory.}.


\subsubsection{Non-deterministic Planners}

\begin{figure*}[h]
\centering
\includegraphics[width=0.5\linewidth]{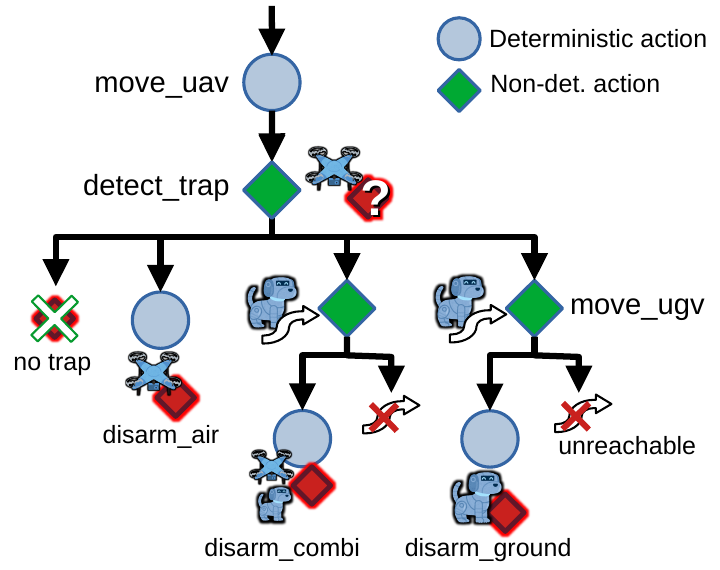}
\caption{A non-deterministic (ND) planner will output a policy as an AND-OR tree, with each ND action creating new branches for each possible outcome.}
\label{fig:nd_plans}
\end{figure*}

The potential outcomes of \texttt{detect} and \texttt{move} actions, rather than being managed reactively during execution, can be addressed proactively at the planning stage. Non-deterministic planners can generate contingency plans that account for alternative snare identifications and possible \texttt{move} failures, as illustrated in Fig.~\ref{fig:nd_plans}, using the PDDL \texttt{oneof} operator in the action effects. Current state-of-the-art ND planners, such as Paladinus~\cite{Pereira2022_Paladinus} or PR2~\cite{Muise2024-PR2} have been tested in our use-case, with PR2 having been fully integrated into AMPLIFIED~\footnote{The ND domain and problem PDDL files used for PR2 are available in the \texttt{`nd\_pddl`} directory.}.


We also consider ND hierarchical planning. To the best of our knowledge, the current only available ND hierarchical planner is the Koala FOND-HTN planner~\cite{Yousefi2024-FONDHTN}. Using Koala, a complete branching plan was obtained, tackling all snare types as well as UGV movement failures.
Using the work of~\cite{Pelletier2025-FormalNDPlans}, the branching plan obtained from both PR2 and Koala is factorized and transformed into a composite skill, which can be verified and used for code-generation. The executor then directly uses the generated code to run the plan. This factorization step, in our case, makes model-checking much easier, as it reduces the exponential growth of the non-deterministic solution, resulting, in the best cases, in a linear growth of the plan size and resulting Petri-net state-space with regards to the number of objectives.  

\subsection{Proposed criteria for the evaluation of planning and execution solutions using AMPLIFIED}

Considering the previously mentioned planners and their implementation in the planning and execution toolchain, we propose the following criteria for evaluating the usability and integrability of planners using the AMPLIFIED pipeline and the antipoaching use-case. The provided list of criteria is non-exhaustive, and can evolve as we explore different planners, planning and execution frameworks (e.g. other than AMPLE) and new use cases. Most of these criteria are meant to be qualitative to encourage good software practices, integrability and usability. More quantitative criteria like planning time or maximum number of replanning per trap are also given for reference.
\begin{enumerate}
    \item \emph{Integrability}: this criterion assesses by checking the planner's source code language (if available), if a high-level, user-friendly interface exists or not, output plan informations (plan actions and parameters, outcome branches for ND planners, predicates values at each plan step).
    \item \emph{Usability}: this criterion evaluates if the source code can be used as-is and code was recently maintained.
    \item \emph{Initial planning time}: gives the planning time for an instance of three traps (initially assumed as combined traps for classical planners), with two agents, one UAV and one UGV (as obtained on an Intel® Core™ Ultra 7 155H 22 cores, averaged over 5 runs).
    \item \emph{Model-Checking time and state-space size}: gives the cumulative time for Petri net generation, state-space construction and reachability analysis (for a plan with three traps, averaged over 5 runs), as well as state-space size.
    \item \emph{Number of replanning requests per snare}: will be compared to the theoretical maximum number of planning instances, given the ND actions in the use-case and the implemented planner/execution algorithm.
    \item \emph{Unnecessary actions}: actions in the computed plans will be checked if they do not contribute to achieve goals.
\end{enumerate}

Conventional quantitative performance benchmarking is out of the scope of this paper. However, as a brief report on the performance, there was no noticeable difference between the total planning and execution time between each solution: ND planners take longer to output a complete plan, but this is compensated with the additional replanning step necessary for the classical planners.

Table~\ref{tab:planner_results} presents the results for the planners implementations into AMPLIFIED for each criteria. All tested planners are open-source, recently updated and written in languages supported by ROS2, so their integration in robotic applications is not an issue. However, the output format was different for all planners except for FD via UP, since UP offers a standardized Python object to represent sequential plans. This lack of standardization for planners not integrated in UP make it particularly challenging to switch between different planners when testing different solutions. Most planners did not require any modification of their source code in order to extract plan information. Only minor bugs were present in PR2, which is normal as the repository states the source code of PR2 is still under work at the moment this paper was written. 
For the number of replanning instances, only Koala allowed for a complete plan before execution, without the necessity for replanning. PR2 needed replanning when UGV \texttt{move} actions would fail, as we will detail in the next section about modelling limitations. FD and PANDA needed replanning for both the \texttt{detect} and the UGV \texttt{move} actions outcomes, as illustrated in Fig.~\ref{fig:plan_replan}.
Finally, unnecessary actions never appear when using hierarchical planners, as the task models guide the planner, while FD and PR2 can yield unnecessary or absurd actions, as we will discuss in the next section.


\begin{table*}[h]
\begin{center}
\small
\begin{tabular}{|| c || c | c | c | c | c | c | c | c | c ||} 
 \hline
 Planner & 1. Integrability & 2. Usability & \makecell {3. No.\\ Replan.} & \makecell{4. Plan.\\ Time} & \makecell{5. Model\\Checking} & 6. Unnecessary actions \\
 \hline\hline
\makecell{FD~\cite{Helmert2006_FD}\\ via UP~\cite{UnifiedPlanning2025}} & \makecell{Python library\\Support for ROS2\\Plans as Python object} & Yes & 2 & $0.286s$ & \makecell{$0.152s$\\1027 states} & \makecell{Possible (dependent\\ of the domain definition\\ and planner's heuristic)} \\ 
 \hline
 PANDA~\cite{Holler2021-Panda} & \makecell{C++ library\\ Plans as a list of \\actions with parameters} & Yes & 2 & $0.813s$ & \makecell{$0.136s$\\1027 states} & \makecell {No (hierarchical tasks\\ allow users to prepare\\ efficient plans)} \\
 \hline
\makecell{PR2~\cite{Muise2024-PR2},\\Paladinus~\cite{Pereira2022_Paladinus}} & \makecell{C++ library\\Plan as directed graph\\ but with partial\\ informations} & \makecell{Minor bugs\\} & 1 & $1.735s$ & \makecell{$0.159s$\\1402 states} & \makecell{Yes if UGV movement\\ failures are added\\ to the domain} \\
 \hline 
 Koala~\cite{Yousefi2024-FONDHTN} & \makecell{Rust library\\Plan as directed graph} & \makecell{Minor log\\ changes} & 0 & $9.117s$ & \makecell{$0.154s$\\1408 states} & \makecell{No (again thanks\\ to hierarchical tasks)} \\
 \hline
\end{tabular}
\end{center}
\caption{Planners results for the proposed criteria using the presented simulation toolchain as a common base test bench.}
\label{tab:planner_results}
\end{table*}

All up-to-date results are publicly available on the gitlab repository of AMPLIFIED, and will be completed with new planning/execution frameworks for comparison.
\subsection{Limitations encountered for each planner}

\subsubsection{Integrability and usability issues}

As a general feedback, classical planners are the easiest to use and integrate, especially thanks to the effort from the UP community, and the execution of the sequential plans are the most straightforward. More elaborated approaches can be used, such as proactive planning to prepare alternative plans for each possible outcome when an action is performed, as suggested by~\cite{t2016proactive}, and integrated into AMPLE. However, getting alternative plans for each possible outcome by repeatedly calling the planner with new hypothesis may not be as optimal as calling a ND planner once. ND planners, having yet to be integrated with UP, still required a bigger engineering effort to be integrated and used in the toolchain, in order to run the planner with the right parameters (i.e., heuristic, action selection). Extracting a complete output with the plan branching structure and state predicates at each plan step is also not supported natively.

\subsubsection{Performance and scalability limitations}

The main disadvantage of ND planners lies in their planning time, growing exponentially with the number of snares. The benefit, however, is a far simpler and more reliable execution step with minimal online (re)planning. Operationally, the expensive planning phase can be performed as a one-time, offline step at the beginning of the mission, using hardware with more computational power, thereby freeing the deployed robots to execute the pre-computed plan efficiently. This is especially important if the action of remaining idle (while waiting for an online replanning) incurs additional cost. Additionally, the sequential plan obtained from classical planners does not allow for a thorough verification step before execution, while branching plans obtained from ND planners, once written as a composite skill, allow to perform a-priori model-checking on all future outcomes.

\subsubsection{Avoiding unnecessary actions: modelling difficulties and language expressivity}

The definition of the plan goals as ordered tasks allows for soft-goals to be computed to avoid unnecessary actions. Nonetheless, the computational time quickly explodes with the number of snares, so the size of the problem that can be solved is more limited than with classical planners in our test case. The source code of the planner was slightly altered in order to extract a more usable policy, but with only minor changes to logging functions.

For now, we only consider two heterogenous robots: one UAV and one UGV, and all snare locations are known at the beginning of the mission. The definition of goals for the tested planners was also an issue: for now, PDDL only allows to define one goal as a logical expression, while we would like to define many \textit{sub-goals}, among which some may be unattainable but still need to be attempted. This is the case for instance if a snare type is \textit{ground} or \textit{combined}, but the UGV cannot reach the location of the snare. Currently, planners that use PDDL and its variants, like FD or PR2, would either stop planning completely, or stop exploring the current branch for PR2 if the goal is unattainable. If the goal is written as a conjunction of sub-goals but one is unattainable, the whole goal is unattainable and planning stops. If the goal is written as a disjunction, then the planning succeeds once one sub-goal is achieved. While this issue can be solved using online-replanning or soft-goals, removing the goal dynamically, being able to verify all possible branches before execution can be beneficial. One solution to still get a complete plan tree from PR2 regardless of the unachieved sub-goals, was to use an abstract action called \texttt{attempted\_trap} which allowed to reach the sub-goal despite the snare being unreachable for UGVs. However, this led to many absurd decisions in the output plan, such as unnecessary \texttt{move} actions from the UGV and UAV, or sending the UGV to all locations to assess if they are unreachable or not, as it was the fastest way to reach the sub-goal for the planner's heuristic.

\section{Conclusion and Future Work}

We presented AMPLIFIED, a modular toolchain for evaluating planning and execution solutions for robotic missions. Thanks to the modular architecture built on a ROS2 backbone, default components can be swapped. In this work, we tailored the toolchain to be used off-the-shelf for comparing deliberative functions of teams of autonomous robots, the execution of planning solutions, and the verifiability of this execution, given a formal model of the execution layer, to assess its validity.

Using an antipoaching scenario, we implemented four planners using the toolchain in order to assess criteria for usability and integrability. Two classical planners, FD (classical planner) in the Unified-Planning library and PANDA (a HTN planner), and two non-deterministic planners, PR2 and Koala (hierarchical ND planner) were considered. Based on this selection, we created qualitative criteria such as out-of-the-box usability, source code alteration, necessity for replanning during execution, and if unnecessary actions are included in the plan.
The limitations highlighted in this paper show a crucial need for online \textit{anytime} planners, with the ability to be called at any time before or during the execution of a plan, exploring branches on-demand to prepare alternative plans, and change predicate states synchronously between the executor and the planner, without having to stop the execution entirely for replanning.  

Aiming at further refining these criteria, more use-cases will be added to AMPLIFIED, such as Search And Rescue missions, where locations of missing subjects are unknown at first and have to be actively searched, GNSS-denied navigation tasks for a fleet of UUVs (Underwater Unmanned Vehicles) with coordination constraints, etc. Criteria on the executor part will also be considered in the future, such as efficient execution, with robots ideally never idle during the mission such as seen in scheduling problem solvers like Aries~\cite{BitMonnot2023-Aries}, proactive approaches that prepare alternative plans during execution, or a more active use of formal verification.

Finally, this toolchain will allow for stronger model-checking to be developed, now that all layers have been formalized. Model-checking of the mission execution could call the same execution and functional layers code, rather than abstract models of those layers, allowing for more intricate offline and online verification. For instance, offline path planning results, from a-priori maps of the environment, could be used by the formal models to determine battery consumption and actions feasibility. Planners can also directly call the model-checker during planning, in order to ensure plan feasibility from the planning phase.

\subsubsection{Acknowledgments.}
This work was funded by the National Research Agency (ANR) grant ANR-22-CE92-0011-02 and by the Deutsche Forschungsgemeinschaft (DFG) grant KI 2731/1-1 (CHIP-GT).

\pagebreak
\bibliographystyle{cas-model2-names}
\bibliography{aaai2026}

\end{document}

%% file: HDDL.tex
\usepackage{xcolor}

\definecolor{gray}{HTML}{666666}		
\definecolor{lightblue}{HTML}{006699}		
\definecolor{darkblue}{HTML}{003355}		
\definecolor{lightgreen}{HTML}{669900}		
\definecolor{bluegreen}{HTML}{33997e}		
\definecolor{orange}{HTML}{e2661a}		
\definecolor{purple}{HTML}{7d4793}		
\definecolor{commentscolor}{rgb}{0,0.6,0}
\definecolor{numbercolor}{rgb}{0.5,0.5,0.5}
\definecolor{stringcolor}{rgb}{0.2,0.6,0.8}
\definecolor{backcolor}{rgb}{0.93,0.93,0.93}
\definecolor{keywordcolor}{rgb}{0,0,0.75}
\definecolor{keywordcolorbis}{rgb}{0,0.6,0.5}
\definecolor{identifiercolor}{rgb}{0.25,0.25,0.25}

\lstdefinelanguage{HDDL}{
    alsoletter = {-,?,:},
    morekeywords=[1]{
        define,domain,problem,:domain,:requirements,:typing,:hierarchy,:equality,:negative-preconditions,
        :method-preconditions,:universal-preconditions,:universal-effects,:existential-preconditions,
        :types,:predicates,:action,:parameters,:precondition,:effect,
        :task,:method,:subtasks,:tasks,:ordered-subtasks,:ordered-tasks,:ordering,:constraints,
        :htn,:init,:goal,:objects,
    },
    morekeywords=[2]{
        not,and,or,oneof,forall,exists
    },
    morekeywords=[3]{
        ?o, ?l, ?r, ?from, ?to, ?t
    },
    morecomment = [l]{//},
    morecomment = [s]{/*}{*/},
    morecomment = [s]{/**}{*/},
    keywordstyle = [1]\color{blue}\bfseries,
    keywordstyle = [2]\color{darkblue}\bfseries,
    keywordstyle = [3]\color{lightblue}\bfseries,
    commentstyle = \color{lightgreen}
}

\lstdefinestyle{HDDL}{
    language=HDDL,
    basicstyle=\ttfamily\small\color{black},
    identifierstyle=\color{identifiercolor},
    commentstyle=\color{commentscolor},
    numberstyle=\scriptsize\color{numbercolor},
    stringstyle=\color{stringcolor},
    keywordstyle=\bfseries\color{keywordcolor},
    keywordstyle={[2]\bfseries\color{keywordcolorbis}},
    breakatwhitespace=true,
    breaklines=true,
    keepspaces=true,
    numbers=left,
    numbersep=0pt,
    showspaces=false,
    showstringspaces=false,
    showtabs=false,
    tabsize=2,
}


%% file: robot_language.tex
\lstdefinelanguage{robotLanguage}{
    morekeywords = [1]{skillset},
    morekeywords = [2]{abstract_skill,secondary,optional,sequence,parallel,race,try,data, resource, event, skill},
    morekeywords = [3]{initial,if,else,case,do,match,body,robot, guard, input, output, precondition, start, invariant, progress, update, interrupt, success, failure},
    morekeywords = [4]{period},
    otherkeywords = {!,>,<,.,;,-,=,not,true,false},
    morekeywords = [5]{!,-,>,<,=,.},
    morekeywords = [6]{not,and},
    morekeywords = [7]{true,false},
    morecomment = [l]{//},
    morecomment = [s]{/*}{*/},
    morecomment = [s]{/**}{*/},
    keywordstyle = [1]\color{lightblue}\bfseries,
    keywordstyle = [2]\color{lightblue}\bfseries,
    keywordstyle = [3]\color{lightblue}\bfseries,
    keywordstyle = [4]\color{lightblue}\ttfamily,
    keywordstyle = [5]\color{orange}\ttfamily,
    keywordstyle = [6]\color{lightblue}\ttfamily,
    keywordstyle = [7]\color{darkblue}\ttfamily,
    commentstyle = \color{lightgreen}
}
\lstdefinestyle{rotboLanguage}{
    language=rotboLanguage,
    basicstyle=\ttfamily\small\color{black},
    identifierstyle=\color{identifiercolor},
    commentstyle=\color{commentscolor},
    numberstyle=\scriptsize\color{numbercolor},
    stringstyle=\color{stringcolor},
    keywordstyle=\bfseries\color{keywordcolor},
    keywordstyle={[2]\bfseries\color{keywordcolorbis}},
    breakatwhitespace=true,
    breaklines=true,
    keepspaces=true,
    numbers=left,
    numbersep=0pt,
    showspaces=false,
    showstringspaces=false,
    showtabs=false,
    tabsize=2,
}

%% file: RLC.tex
\lstdefinelanguage{robotLanguage}{
    morekeywords = [1]{skillset},
    morekeywords = [2]{abstract_skill,secondary,optional,sequence,parallel,race,try,data, resource, event, skill},
    morekeywords = [3]{initial,if,else,case,do,match,body,robot, guard, input, output, precondition, start, invariant, progress, update, interrupt, success, failure},
    morekeywords = [4]{period},
    otherkeywords = {!,>,<,.,;,-,=,not,true,false},
    morekeywords = [5]{!,-,>,<,=,.},
    morekeywords = [6]{not,and},
    morekeywords = [7]{true,false},
    morecomment = [l]{//},
    morecomment = [s]{/*}{*/},
    morecomment = [s]{/**}{*/},
    keywordstyle = [1]\color{lightblue}\bfseries,
    keywordstyle = [2]\color{lightblue}\bfseries,
    keywordstyle = [3]\color{lightblue}\bfseries,
    keywordstyle = [4]\color{lightblue}\ttfamily,
    keywordstyle = [5]\color{orange}\ttfamily,
    keywordstyle = [6]\color{lightblue}\ttfamily,
    keywordstyle = [7]\color{darkblue}\ttfamily,
    commentstyle = \color{lightgreen}
}
\lstdefinestyle{rotboLanguage}{
    language=rotboLanguage,
    basicstyle=\ttfamily\small\color{black},
    identifierstyle=\color{identifiercolor},
    commentstyle=\color{commentscolor},
    numberstyle=\scriptsize\color{numbercolor},
    stringstyle=\color{stringcolor},
    keywordstyle=\bfseries\color{keywordcolor},
    keywordstyle={[2]\bfseries\color{keywordcolorbis}},
    breakatwhitespace=true,
    breaklines=true,
    keepspaces=true,
    numbers=left,
    numbersep=0pt,
    showspaces=false,
    showstringspaces=false,
    showtabs=false,
    tabsize=2,
}